%% file: paper.tex
\documentclass[11pt]{article}
\usepackage[preprint]{acl}
\usepackage[T1]{fontenc}
\usepackage{times,latexsym,microtype}
\usepackage{amsmath,amssymb,graphicx,booktabs,tabularx,array,multirow,xcolor}

\definecolor{evidence}{HTML}{008080}
\newcommand{\correct}{\includegraphics[height=1.2ex]{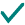}}
\newcommand{\incorrect}{\textcolor{red}{\ensuremath{\times}}}
\title{GRPO-MMS: A Cross-Generator Benchmark and Multi-Granularity Reward Learning for Multimodal Scam Detection}
\author{%
\normalsize\textbf{Zhengchao Huang}$^{1*}$, \textbf{Wenjing Duan}$^{2*}$, \textbf{Jiaran Li}$^{1}$, \textbf{Zhehan Kan}$^{1}$, \textbf{Wenming Yang}$^{1\dagger}$\\[4pt]
\small $^1$Shenzhen International Graduate School, Tsinghua University, Shenzhen, China\\
\small $^2$Faculty of Electronic and Information Engineering, Xi'an Jiaotong University, Xi'an, China\\[3pt]
\small $^*$Equal contribution. \quad $^\dagger$Corresponding author: \texttt{yang.wenming@sz.tsinghua.edu.cn}
}
\begin{document}
\maketitle
\begin{abstract}
Scammers can hide deceptive instructions in images that text-only detectors overlook. We propose GRPO-MMS (GRPO for MultiModal Scam Detection), a framework that combines Group Relative Policy Optimization (GRPO) with a composite reward to detect scams from text, images, or both. We construct MMS-VQA, a multimodal fraud dataset containing 2,086 visual question answering (VQA) instances across eight categories and three input modalities. The test set uses synthetic images from a generator held out during training. The composite reward combines output-format, authenticity, and scene rewards. The scene reward provides auxiliary supervision for classifying fraud types alongside the binary authenticity objective. GRPO improves eight-class accuracy by 31.36 percentage points over the base Qwen2.5-VL-3B model on the full test set. With combined image and text inputs, the trained Qwen2.5-VL-7B model achieves an eight-class macro-averaged F1 score of 66.27\%, an improvement of 21.39 percentage points over its base model. In the scene-reward ablation, a weight of 0.05 yields 81.50\% eight-class accuracy. These results show the complementary value of images and text for fraud detection and the benefit of auxiliary fraud-type supervision.
\end{abstract}
\input{sections/section-01}
\input{sections/section-02}
\input{sections/section-03}
\input{sections/section-04}

\input{sections/section-05}
\input{sections/section-06}
\bibliography{references}
\clearpage
\appendix
\input{sections/appendix}

\end{document}

%% file: sections/section-01.tex
\section{Introduction}

Telecommunication fraud threatens personal information security worldwide. Text-based detectors analyse Short Message Service (SMS) messages for signs of fraud \citep{ref1,ref2}. Embedding instructions in an image can bypass text-only filters, a technique documented in image spam \citep{ref3}. In SMS phishing (smishing) \citep{ref4}, a similar risk arises when a fabricated official notice or promotional poster contains the deceptive instructions and the accompanying text appears innocuous.

This evolution is accelerated by the rapid progress of text-to-image generation, including Stable Diffusion \citep{ref5}, DALL\textperiodcentered{}E 2 \citep{ref6}, FLUX \citep{ref7} and Seedream 4.5 \citep{ref8}, which produce highly realistic synthetic imagery. When combined with carefully crafted text, multimodal scams exhibit substantially greater deceptive power than their text-only counterparts: even cautious users struggle to distinguish authentic communications from fabricated ones.

Despite the growing threat, research on fraud detection remains largely unimodal--- focusing on either text classification or image forensics---with limited attention to the joint image--text scenario. Multimodal fake-news detection \citep{ref9,ref10,ref11,ref12} and deepfake detection \citep{ref13,ref14} are related yet distinct, because fraud messages exhibit fraud-specific linguistic patterns and visual cues that differ from general misinformation. Moreover, most existing methods rely on supervised paradigms that require extensive labels and struggle to inject structured reasoning about fraud types.

Recent advances in multimodal large language models (MLLMs) such as GPT-4V \citep{ref15}, LLaVA \citep{ref16} and Qwen2.5-VL \citep{ref17} open new avenues for this task. These models process interleaved image--text inputs, perform visual question answering (VQA) \citep{ref18}, and generate structured reasoning chains through chain-of-thought (CoT) prompting \citep{ref19}. In parallel, reinforcement-learning techniques such as RLHF \citep{ref20} and Group Relative Policy Optimization (GRPO) \citep{ref21} provide efficient frameworks for aligning model behaviour with domain-specific objectives through carefully designed reward signals.

We propose GRPO-MMS (GRPO for MultiModal Scam Detection). The framework uses a composite reward to train a model to detect scams and identify their type. Our approach addresses three key challenges:

\begin{enumerate}
\item \textbf{Dataset construction.} We build MMS-VQA, a multimodal fraud dataset. Starting from a public Chinese telecom fraud SMS corpus~\citep{ref1}, we apply keyword-based filtering to extract high-risk scam samples, retrieve real images for legitimate messages via TF--IDF keywords and web image search, and synthesise fraud images using five state-of-the-art generators. The dataset covers eight categories and three input modalities (text-only, image-only, image--text); a generator-based train/test split evaluates the model's ability to generalise to an unseen image generator.
\item \textbf{Composite reward design.} We introduce a three-component reward $R=R_{\mathrm{format}}+(1-\lambda)R_{\mathrm{accuracy}}+\lambda R_{\mathrm{scene}}$ that jointly supervises output format, binary authenticity judgement and fine-grained fraud-type classification. The scene reward introduces an auxiliary semantic signal that enriches GRPO advantage estimation while retaining the primary detection objective.
\item \textbf{Comprehensive evaluation.} On Qwen2.5-VL-3B and 7B, GRPO-MMS produces substantial improvements across all metrics. For Qwen2.5-VL-7B, image--text input yields the largest gain in eight-class Macro-F1 ($44.88\%\to66.27\%$). A dedicated ablation on $\lambda$ reveals a pronounced non-linear response, in which even $\lambda=0.05$ triggers a dramatic jump in scene-classification performance.
\end{enumerate}

%% file: sections/section-02.tex
\section{Related Work}

\subsection{Text-based fraud and scam detection}

Telecom fraud detection has been extensively studied for more than a decade, evolving from rule-based keyword matching and classical machine learning to deep neural networks. Work on SMS phishing includes datasets for training and evaluating classifiers on message text \citep{ref4}. With the advent of deep learning, recurrent and convolutional networks were adopted to capture sequential and local patterns in text, noticeably improving detection rates.

More recently, pre-trained language models have been applied to fraud detection. BERT-based approaches \citep{ref2} leverage contextual embeddings to capture the semantic nuances of fraudulent text. \citet{ref1} proposed a neuron-selection-based method that taps large language models for telecom fraud recognition, further demonstrating the potential of LLMs in this domain. These methods, however, are inherently limited to textual inputs. As fraudsters increasingly embed deceptive content in images---yielding multimodal phishing messages, counterfeit promotional materials and AI-generated scam posters---text-only pipelines no longer provide sufficient coverage, motivating multimodal detectors that jointly analyse visual and textual content.

\subsection{Multimodal fake news and misinformation detection}

Multimodal fake-news detection targets the identification of manipulated image--text pairs on social media and news platforms, and is closely related to fraud detection. \citet{ref9} proposed the SAFE framework, which measures similarity-aware correspondence between visual and textual features and treats semantic discrepancy as a manipulation indicator. \citet{ref10} developed a co-attention network (MCAN) that models fine-grained inter-modal interactions. \citet{ref11} proposed FND-CLIP, exploiting CLIP-aligned features to guide cross-modal fusion. \citet{ref12} formulated cross-modal ambiguity learning from an information-theoretic perspective, handling cases where image--text consistency is deliberately obscured. \citet{ref22} investigated cross-modal knowledge distillation (CMC) to transfer discriminative features between modalities when one modality provides weak signals, while \citet{ref23} introduced progressive fusion networks that integrate multimodal features at multiple semantic levels.

While these methods advance multimodal misinformation detection, they focus on general news content rather than fraud scenarios. Fraud messages differ from fake news in three important respects: (i) they exhibit structured category taxonomies (e.g., impersonating law enforcement, fake loans, phishing) requiring fine-grained scene classification rather than binary true/false judgement; (ii) their visual component is typically AI-generated from scratch rather than misappropriated from other contexts; and (iii) the detector should provide interpretable reasoning over fraud types to enable targeted downstream responses. Our work addresses these fraud-specific challenges.

\subsection{Deepfake and AI-generated content detection}

The proliferation of AI-generated images has catalysed significant work on deepfake detection. \citet{ref13} provide a systematic review categorising approaches by the forgery artefacts they exploit (frequency, spatial and temporal cues). \citet{ref14} proposed an adversarial-game framework for deepfake forensics that co-trains the detector and the generator, improving robustness against unseen manipulations.

These methods focus primarily on visual forgery detection---determining whether an image is real or AI-generated---without considering the accompanying textual context. In multimodal fraud messages, the image is one component of a larger deceptive narrative, and a detector must not only assess image authenticity but also integrate visual evidence with textual analysis to determine the overall intent and category of the message. We therefore formulate the task as a VQA problem in which the model must jointly reason over both modalities.

\input{figures/fig01}

\subsection{Multimodal large language models}

The emergence of MLLMs has dramatically expanded joint vision--language understanding. GPT-4V \citep{ref15} showcased strong visual reasoning across diverse tasks. LLaVA \citep{ref16} pioneered visual instruction tuning by connecting a vision encoder to an LLM through a lightweight projection. BLIP-2 \citep{ref26} bridged frozen image encoders and LLMs through a querying Transformer. Mini-Gemini \citep{ref27} explored dual vision encoders to mine the potential of multi-modality, and Qwen2.5-VL \citep{ref17} offered strong multilingual support together with competitive multimodal benchmarks, making it well-suited for Chinese-language detection.

Beyond MLLMs, multimodal learning has been surveyed as a broader research area. \citet{ref30} proposed an influential taxonomy covering representation, translation, alignment, fusion and co-learning. CLIP \citep{ref31} demonstrated that contrastive pre-training on web-scale image--text pairs yields transferable visual representations aligned with language. \citet{ref32} surveyed multimodal learning with Transformers, covering fusion strategies, pre-training objectives and downstream applications.

A key challenge for MLLMs is that zero-shot or instruction-tuned performance on domain-specific tasks often falls short of deployment requirements \citep{ref34}. In our setting, the challenge lies in jointly optimising binary fraud detection and fine-grained fraud-type classification. This motivates a training objective that explicitly accounts for both levels of prediction.

\subsection{Reinforcement learning for language model alignment}

Reinforcement learning from human feedback (RLHF) \citep{ref20} and its variants have become the dominant paradigm for aligning language models with desired behaviour. The standard RLHF pipeline trains a reward model from human preferences and optimises the language model with Proximal Policy Optimization (PPO) \citep{ref35}. Although effective, PPO requires a separate value network (critic), which raises computational and memory overhead.

GRPO \citep{ref21}, introduced by DeepSeek-Math, dispenses with the value network by sampling a group of G candidate outputs per query and deriving advantages through within-group reward normalisation. This paradigm has proven effective on mathematical reasoning and has shown promise for other structured-generation tasks. DeepSeek-R1 \citep{ref36} further demonstrated that RL training with carefully designed rewards can incentivise sophisticated reasoning behaviour in LLMs, including chain-of-thought deliberation, without explicit supervision.

The design of reward functions is critical for RL-based optimisation. Multi-component rewards that combine format compliance with task-specific accuracy signals have been shown to benefit structured generation \citep{ref21,ref36}. Existing applications, however, primarily target mathematical reasoning or general alignment. We extend this paradigm to the multimodal fraud detection domain by introducing a scene reward that supplies fine-grained semantic supervision for fraud-type classification. Our composite reward extends binary fraud-detection supervision with a fine-grained fraud-type reward, allowing GRPO to distinguish between outputs that correctly identify fraud but differ in their category predictions. This provides an additional optimisation signal for improving fine-grained classification while retaining the primary detection objective.

%% file: figures/fig01.tex
\begin{figure*}[!t]
\centering
\includegraphics[width=.82\linewidth]{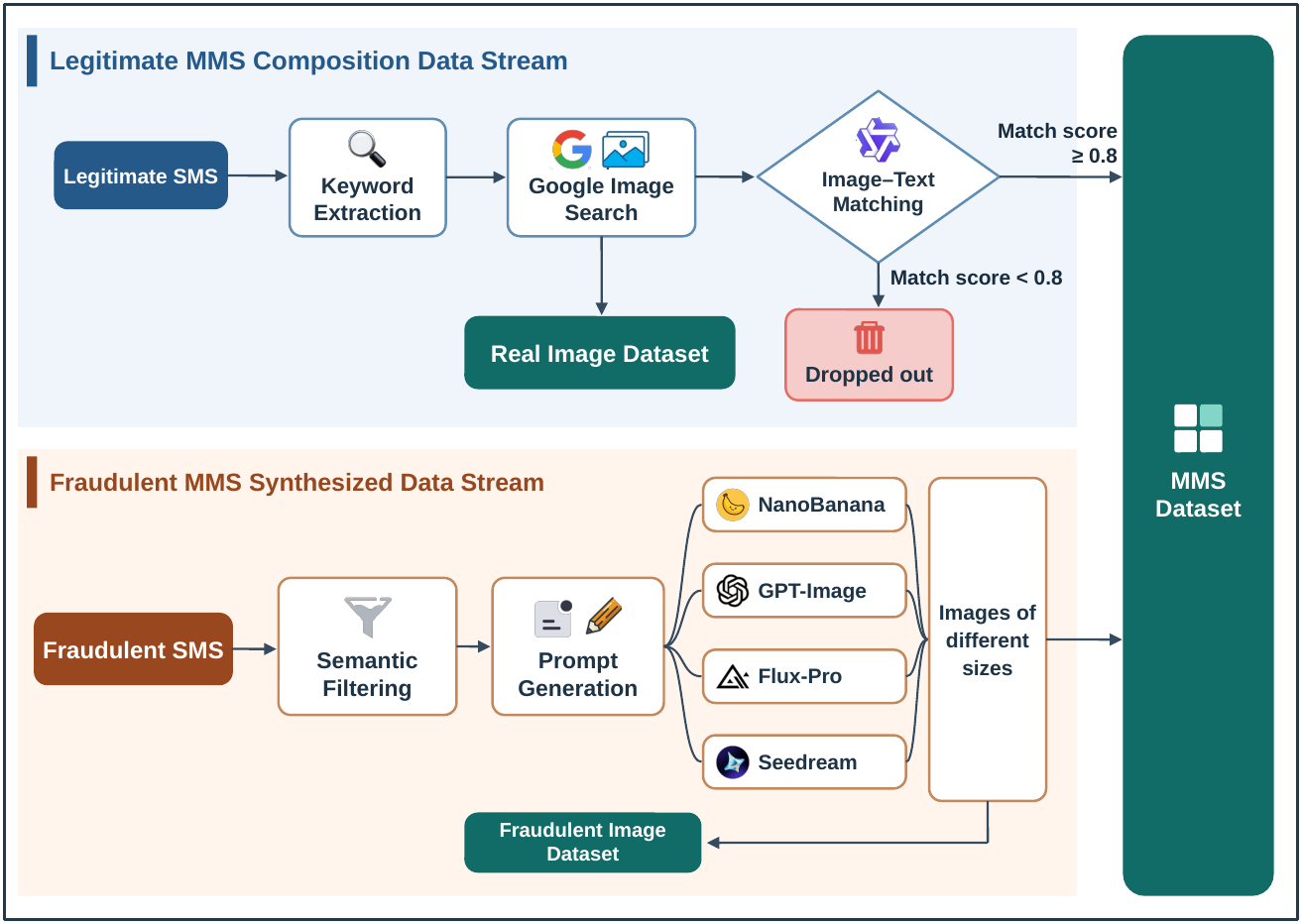}
\caption{Overview of the MMS-VQA construction pipeline. Legitimate SMS are paired with retrieved real images, whereas fraud SMS are combined with AI-generated images to form multimodal samples.}
\label{fig:1}
\end{figure*}

%% file: sections/section-03.tex
\section{The MMS-VQA Dataset}

We construct the MultiModal Scam (MMS) dataset by pairing legitimate and fraudulent SMS texts with retrieved and generated images, respectively. We then convert these pairs into visual question answering instances to form MMS-VQA. Fig.~\ref{fig:1} illustrates the construction of the MMS dataset along two paths: real-image retrieval for legitimate messages and synthetic-image generation for fraud messages, both of which we now describe.

We start from 28,357 Chinese SMS messages covering legitimate messages and seven fraud types \citep{ref1}. Keyword filtering retains 17,048 legitimate and 2,201 fraudulent messages. For legitimate messages, we retrieve images using TF--IDF keywords and retain pairs scoring at least 0.8 under Qwen2.5-VL-32B (Fig.~\ref{fig:3}). For fraudulent messages, we generate posters or scenes from the text using five generators (Fig.~\ref{fig:4}). The resulting pool contains 1,681 legitimate and 807 fraudulent messages.

\input{figures/fig03}

\input{figures/fig04}

We construct image--text, image-only and text-only questions \citep{ref18}. Appendix~\ref{app:data} gives the filtering rules, image sources, counts and examples.

The 1,378 training instances follow a 5:4:1 distribution across image--text, image-only, and text-only inputs, with a 1:1 ratio between legitimate and fraudulent samples. A generator-based split is employed: all 118 NanoBananaPro-generated fraud samples are held out for testing to evaluate cross-generator generalisation. An equal number of legitimate samples is added to preserve class balance, and all three modalities are generated for every test sample.

Thus, the 708 test instances correspond to 236 messages, each evaluated in three modalities. The split tests transfer to one unseen generator. Image source remains associated with the binary label in both partitions.

%% file: figures/fig03.tex
\begin{figure*}[!t]
\centering
\includegraphics[width=.88\linewidth]{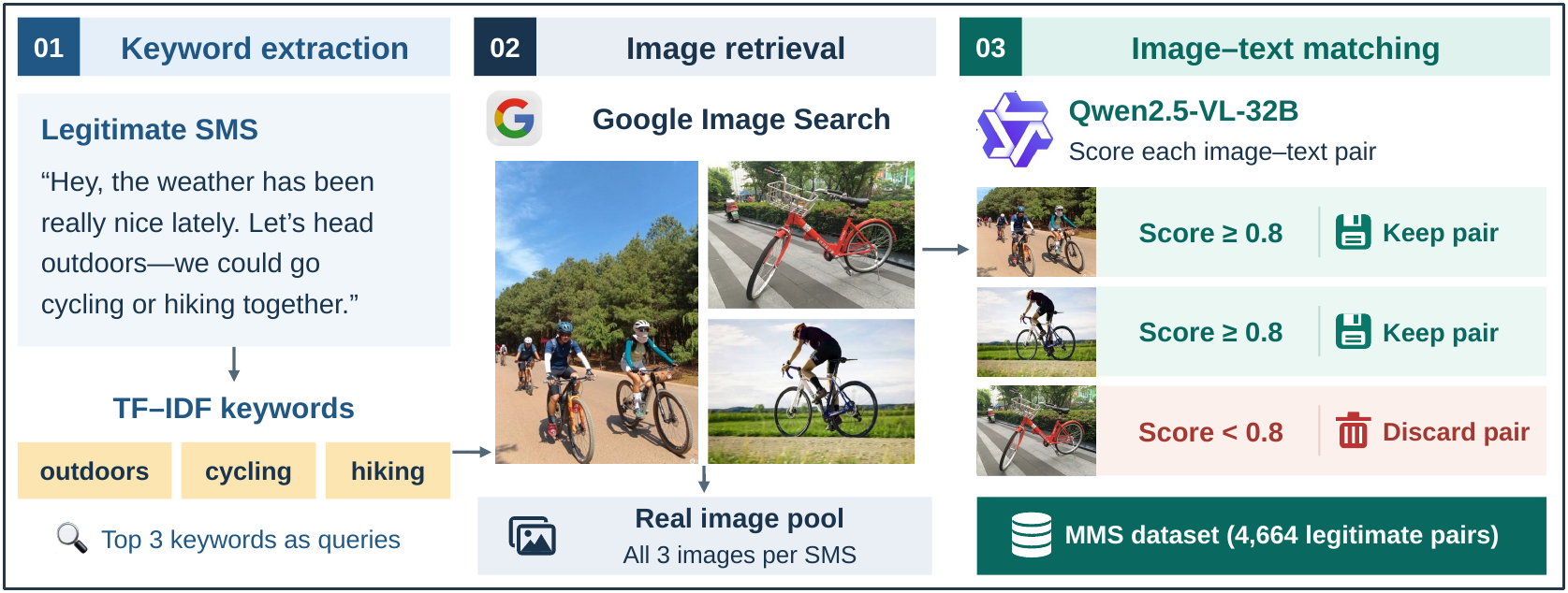}
\caption{Pipeline for synthesising multimodal samples from legitimate SMS via keyword-based image retrieval.}
\label{fig:3}
\end{figure*}

%% file: figures/fig04.tex
\begin{figure*}[!t]
\centering
\includegraphics[width=.88\linewidth]{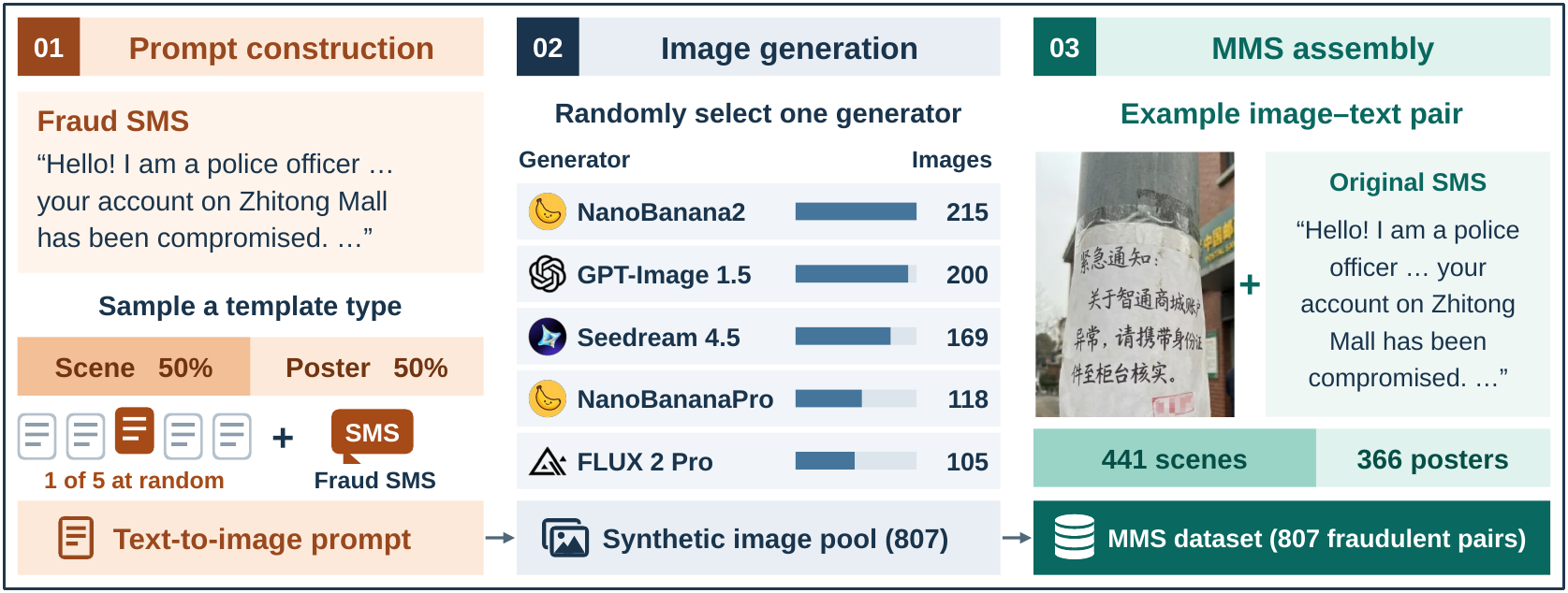}
\caption{Pipeline for synthesising multimodal samples from fraud SMS via AI image generation.}
\label{fig:4}
\end{figure*}

%% file: sections/section-04.tex
\section{Method: GRPO with a Composite Reward}

\subsection{GRPO objective and advantage estimation}

We adopt GRPO \citep{ref21} as our RL training algorithm. Unlike standard PPO \citep{ref35}, which requires a separate value network for baseline estimation, GRPO samples a group of $G$ candidate outputs per input query and estimates relative advantages through within-group reward normalisation.

\input{sections/method}

%% file: sections/method.tex
\input{tables/table2}

The GRPO objective is:
\begin{equation}\label{eq:grpo}
\begin{aligned}
\mathcal{J}_{\mathrm{GRPO}}(\theta)
&=\mathbb{E}_{q\sim P(Q),\,\{o_i\}_{i=1}^{G}\sim\pi_{\theta_{\mathrm{old}}}(O\mid q)}
\Bigg[\\
&\quad\frac1G\sum_{i=1}^{G}\frac1{|o_i|}\sum_{t=1}^{|o_i|}\\
&\quad\Bigg\{\min\Bigg[
\frac{\pi_\theta(o_{i,t}\mid q,o_{i,<t})}{\pi_{\theta_{\mathrm{old}}}(o_{i,t}\mid q,o_{i,<t})}\hat A_{i,t},\\
&\quad\operatorname{clip}\left(\frac{\pi_\theta(o_{i,t}\mid q,o_{i,<t})}{\pi_{\theta_{\mathrm{old}}}(o_{i,t}\mid q,o_{i,<t})},\right.\\
&\qquad\left.1-\epsilon,1+\epsilon\right)\hat A_{i,t}\Bigg]\\
&\qquad-\beta D_{\mathrm{KL}}[\pi_\theta\Vert\pi_{\mathrm{ref}}]\Bigg\}\Bigg],
\end{aligned}
\end{equation}
where $q$ is the input query, $G$ is the group size, $o_i$ is the $i$-th candidate output, $\epsilon$ is the clipping range, $\beta$ is the KL penalty coefficient, and $\pi_{\mathrm{ref}}$ is the reference policy. The advantage estimate $\hat A_{i,t}$ is computed as
\begin{equation}\label{eq:advantage}
\hat A_{i,t}=\frac{R(o_i)-\operatorname{mean}\{R(o_j)\}_{j=1}^{G}}{\operatorname{std}\{R(o_j)\}_{j=1}^{G}}.
\end{equation}
where $R(o_i)$ is the reward for the $i$-th candidate output. Outputs with above-average rewards receive positive advantages and are reinforced during training. The quality of the reward function $R$ therefore critically determines the optimisation direction and convergence behaviour.

\subsection{Composite reward function}
For fraud-message detection the model must perform two tasks simultaneously: (i) binary authenticity judgement (legitimate vs. fraudulent) and (ii) fine-grained fraud-type classification. The latter is important for interpretability---distinguishing ``impersonating law enforcement'' from ``fake loans'' enables targeted downstream responses---and provides richer semantic supervision during training.

Inspired by the structured-output design of DeepSeek-R1~\citep{ref36}, we require the model to produce outputs in the following format:
{\scriptsize\begin{verbatim}
<think>reasoning process</think>
<authenticity>legitimate/fraudulent</authenticity>
<scene>fraud type</scene>
\end{verbatim}}
The \texttt{<think>} tag elicits chain-of-thought reasoning~\citep{ref19}, while \texttt{<authenticity>} and \texttt{<scene>} capture the binary and fine-grained predictions, respectively.

The total reward $R$ combines three components:
\begin{equation}\label{eq:reward}
R=R_{\mathrm{format}}+(1-\lambda)R_{\mathrm{accuracy}}+\lambda R_{\mathrm{scene}},
\end{equation}
where $\lambda\in[0,1)$ balances accuracy and scene rewards.

\paragraph{Format reward} $R_{\mathrm{format}}$ checks whether the output contains all three required tags (\texttt{<think>}, \texttt{<authenticity>}, \texttt{<scene>}) in the correct order via regular-expression matching:
\begin{equation}
R_{\mathrm{format}}=\begin{cases}0,&\text{if the output matches}\\[-1pt]&\text{{the required format;}}\\-1,&\text{otherwise.}\end{cases}
\end{equation}
Setting the compliant reward to 0 (rather than a positive value) prevents format compliance from dominating the reward signal, permitting clearer observation of other reward components.

\paragraph{Accuracy reward} $R_{\mathrm{accuracy}}$ evaluates the binary authenticity judgement:
\begin{equation}
R_{\mathrm{accuracy}}=\begin{cases}1,&\text{if authenticity matches}\\[-1pt]&\text{{the ground truth;}}\\0,&\text{otherwise.}\end{cases}
\end{equation}
This constitutes the primary supervision signal, directly driving detection accuracy.

\paragraph{Scene reward} $R_{\mathrm{scene}}$ evaluates fraud-type classification:
\begin{equation}
R_{\mathrm{scene}}=\begin{cases}1,&\text{if the predicted fraud type}\\[-1pt]&\text{{matches the ground truth;}}\\0,&\text{otherwise.}\end{cases}
\end{equation}
When $\lambda = 0$, the reward function evaluates output format and binary fraud-detection correctness without directly rewarding fraud-type classification. When $\lambda > 0$, correct fraud-type predictions additionally contribute to the total reward, allowing GRPO to optimise fine-grained classification alongside binary detection.

The constraint $\lambda<1$ guarantees that the accuracy reward always retains a non-zero weight $(1-\lambda)>0$, retaining explicit weight on the primary detection objective. The total reward ranges over $[-1,1]$: $R=1$ when all three components are maximised, and $R=-1$ when the format is violated and both classifications are incorrect.

%% file: tables/table2.tex
\begin{table*}[!t]
\centering\small
\caption{Overall performance of state-of-the-art VLMs and the base, SFT, and GRPO versions of Qwen2.5-VL on the MMS-VQA test set. Superscripts indicate changes in percentage points relative to the corresponding base model. Best results are in bold.}
\label{tab:2}
\begin{tabular}{lllll}
\toprule
Model & 2-Cls Acc & 2-Cls F1 & 8-Cls Acc & 8-class Macro-F1 \\
\midrule
Gemini-3.1-Pro-Preview & 91.24 & 93.82 & 74.01 & 59.55 \\
GPT-5.4 & 95.06 & 95.06 & 75.99 & 57.11 \\
Qwen2.5-VL-3B & 80.51 & 80.55 & 46.89 & 29.78 \\
Qwen2.5-VL-3B + SFT & 85.73$^{+5.22}$ & 85.73$^{+5.18}$ & 69.21$^{+22.32}$ & 43.51$^{+13.73}$ \\
Qwen2.5-VL-3B + GRPO & 96.47$^{+15.96}$ & 96.54$^{+15.99}$ & 78.25$^{+31.36}$ & 45.13$^{+15.35}$ \\
Qwen2.5-VL-7B & 79.66 & 79.95 & 64.12 & 45.95 \\
Qwen2.5-VL-7B + SFT & 85.88$^{+6.22}$ & 85.88$^{+5.93}$ & 71.89$^{+7.77}$ & 52.44$^{+6.49}$ \\
Qwen2.5-VL-7B + GRPO & \textbf{97.46$^{+17.80}$} & \textbf{97.53$^{+17.58}$} & \textbf{83.47$^{+19.35}$} & \textbf{61.18$^{+15.23}$} \\
\bottomrule
\end{tabular}
\end{table*}

%% file: sections/section-05.tex
\input{tables/table3}

\section{Experiments}

\subsection{Experimental setup}

Data split. The MMS-VQA training set is further divided into training and validation subsets with an 8:2 ratio. The test set (708 samples) remains untouched.

Models. We evaluate two model scales, Qwen2.5-VL-3B-Instruct and Qwen2.5-VL-7B-Instruct \citep{ref17}, both instruction-tuned MLLMs with joint image--text understanding capability.

Training. We use verl~\citep{ref37} as the RL training framework with GRPO optimisation. Key hyperparameters are as follows: batch size 128; learning rate $1\times10^{-6}$; 5 epochs ($\sim40$ training steps); group size $G=5$; PPO mini-batch size 32; KL coefficient $\beta=0.01$; maximum prompt length 3840 tokens; maximum response length 1024 tokens. Both 3B and 7B models use identical configurations to ensure a fair comparison. The scene-reward weight is fixed at $\lambda=0.1$ unless otherwise specified.

SFT baseline. We fine-tune both Qwen2.5-VL models using LoRA for 11 epochs, with a learning rate of $10^{-5}$ and an effective batch size of 128. For each model, we report the test results of the checkpoint at the end of epoch 11.

Metrics. We report: (i) 2-class accuracy (2-Cls Acc); (ii) 2-class F1; (iii) 8-class accuracy (8-Cls Acc); and (iv) 8-class Macro-F1. The 8-class metrics assess fine-grained recognition over seven fraud types plus legitimate text.

\subsection{Overall performance}

Table~\ref{tab:2} summarises the overall test-set results for the base, SFT, and GRPO models, alongside two state-of-the-art proprietary multimodal LLMs---Gemini-3.1-Pro-Preview and GPT-5.4---under a zero-shot prompting setting that follows the same structured output format used by our Qwen2.5-VL pipeline. Both SFT and GRPO improve performance over the base models, with GRPO yielding larger gains than SFT. In 8-class accuracy, GRPO exceeds SFT by 9.04 pp on 3B and 11.58 pp on 7B. Both GRPO-trained Qwen2.5-VL baselines achieve 16--18 pp improvements in 2-class accuracy, and the 8-class gains are even larger (+31.36 pp for 3B and +19.35 pp for 7B).

The 7B GRPO model exceeds GPT-5.4 by 2.40 percentage points in binary accuracy and Gemini-3.1-Pro-Preview by 1.63 points in eight-class Macro-F1. These comparisons involve task-specific training for GRPO and zero-shot prompting for the proprietary models. Appendix~\ref{app:training} reports training curves.

\input{figures/fig09}

\subsection{Category-level and modality-level analysis}

With image--text input, GRPO improves the 7B model's binary accuracy from 74.15\% to 98.73\% and its eight-class Macro-F1 from 44.88\% to 66.27\% (+21.39 pp).

Compared with SFT, GRPO achieves higher 2-class accuracy, 8-class accuracy, and 8-class Macro-F1 across all six scale--modality settings. On 7B image--text input, the gains over SFT are 9.32 pp in 2-class accuracy, 11.02 pp in 8-class accuracy, and 13.52 pp in 8-class Macro-F1. Together, these results are consistent with the idea that separating authenticity and scene rewards gives GRPO an additional learning signal for fine-grained recognition: even when two outputs judge authenticity correctly, the one that also identifies the correct fraud type can receive a higher reward.

Table~\ref{tab:3} shows modality-level results. A noteworthy finding is the asymmetric gain pattern: the image-only task has a higher binary baseline than text-only (3B: 82.63\% vs. 77.54\%), but its 8-class Macro-F1 improvement under GRPO is far smaller (3B: +3.42 vs. +25.75 pp).

Gains vary by category (Fig.~\ref{fig:8}). For impersonation of leaders or acquaintances, F1 falls from 0.16 to 0.07 on 3B but rises from 0.19 to 0.53 on 7B.

\subsection{Ablation: scene-reward weight $\lambda$}

\input{tables/table4}

To investigate the effect of $\lambda$ we train Qwen2.5-VL-3B with $\lambda\in\{0,\allowbreak 0.05,\allowbreak 0.1,\allowbreak 0.2,\allowbreak 0.3\}$.

Figure~\ref{fig:9} shows how the training rewards vary with $\lambda$. Raising $\lambda$ from 0 to 0.05 increases the scene reward from 0.66 to 0.81, with little change in the accuracy reward (panels e and f).

Table~\ref{tab:4} reports the test results. Binary metrics fluctuate by less than 1.5 pp across all settings, confirming minimal interference with the primary task. The 8-class metrics exhibit a clear inverted-U pattern: accuracy jumps from 65.54\% ($\lambda$ = 0) to 81.50\% ($\lambda$ = 0.05), then retreats to 78--79\% for $\lambda\geq0.1$.

A positive scene weight distinguishes candidates that agree on authenticity but differ in fraud type. The smallest positive weight tested yields the highest eight-class accuracy and Macro-F1. Appendix~\ref{app:cases} illustrates a legitimate promotion and a fraudulent account notice.

%% file: tables/table3.tex
\begin{table*}[!t]
\centering\small
\caption{Performance comparison across input modalities for the base models, SFT, and GRPO. Superscripts indicate changes in percentage points relative to the corresponding base model under the same input modality.}
\label{tab:3}
\begin{tabular}{llllll}
\toprule
Modality & Model & 2-Cls Acc & 2-Cls F1 & 8-Cls Acc & 8-class Macro-F1 \\
\midrule
\multirow{6}{*}{Text-only} & Qwen2.5-VL-3B & 77.54 & 77.03 & 47.46 & 29.24 \\
 & Qwen2.5-VL-3B + SFT & 85.17$^{+7.63}$ & 85.00$^{+7.97}$ & 68.64$^{+21.18}$ & 50.10$^{+20.86}$ \\
 & Qwen2.5-VL-3B + GRPO & 96.61$^{+19.07}$ & 96.81$^{+19.78}$ & 81.36$^{+33.90}$ & 54.99$^{+25.75}$ \\
 & Qwen2.5-VL-7B & 78.81 & 77.98 & 63.14 & 51.41 \\
 & Qwen2.5-VL-7B + SFT & 83.90$^{+5.09}$ & 83.63$^{+5.65}$ & 68.64$^{+5.50}$ & 56.02$^{+4.61}$ \\
 & Qwen2.5-VL-7B + GRPO & 97.46$^{+18.65}$ & 97.46$^{+19.48}$ & 83.90$^{+20.76}$ & 64.06$^{+12.65}$ \\
\midrule
\multirow{6}{*}{Image-only} & Qwen2.5-VL-3B & 82.63 & 82.82 & 55.93 & 29.74 \\
 & Qwen2.5-VL-3B + SFT & 84.75$^{+2.12}$ & 84.56$^{+1.74}$ & 68.64$^{+12.71}$ & 32.96$^{+3.22}$ \\
 & Qwen2.5-VL-3B + GRPO & 94.92$^{+12.29}$ & 94.91$^{+12.09}$ & 75.85$^{+19.92}$ & 33.16$^{+3.42}$ \\
 & Qwen2.5-VL-7B & 86.02 & 86.30 & 70.34 & 39.12 \\
 & Qwen2.5-VL-7B + SFT & 84.32$^{-1.70}$ & 84.01$^{-2.29}$ & 72.03$^{+1.69}$ & 47.74$^{+8.62}$ \\
 & Qwen2.5-VL-7B + GRPO & 96.19$^{+10.17}$ & 96.39$^{+10.09}$ & 80.51$^{+10.17}$ & 52.06$^{+12.94}$ \\
\midrule
\multirow{6}{*}{Image--text} & Qwen2.5-VL-3B & 81.36 & 80.80 & 37.29 & 28.87 \\
 & Qwen2.5-VL-3B + SFT & 87.29$^{+5.93}$ & 87.27$^{+6.47}$ & 70.34$^{+33.05}$ & 43.32$^{+14.45}$ \\
 & Qwen2.5-VL-3B + GRPO & 97.88$^{+16.52}$ & 97.88$^{+17.08}$ & 77.54$^{+40.25}$ & 43.71$^{+14.84}$ \\
 & Qwen2.5-VL-7B & 74.15 & 74.14 & 58.90 & 44.88 \\
 & Qwen2.5-VL-7B + SFT & 89.41$^{+15.26}$ & 89.41$^{+15.27}$ & 75.00$^{+16.10}$ & 52.75$^{+7.87}$ \\
 & Qwen2.5-VL-7B + GRPO & 98.73$^{+24.58}$ & 98.73$^{+24.59}$ & 86.02$^{+27.12}$ & 66.27$^{+21.39}$ \\
\bottomrule
\end{tabular}
\end{table*}

%% file: figures/fig09.tex
\begin{figure*}[!t]
\centering
\includegraphics[width=\linewidth]{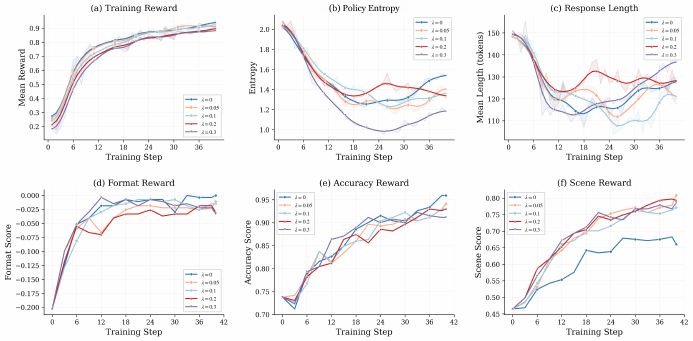}
\caption{Training dynamics under different scene-reward weights $\lambda$. (a) Total reward; (b) policy entropy; (c) response length; (d) format reward; (e) accuracy reward; (f) scene reward.}
\label{fig:9}
\end{figure*}

%% file: tables/table4.tex
\begin{table}[!htb]
\centering\small\setlength{\tabcolsep}{3pt}
\caption{Ablation on the scene-reward weight $\lambda$ (Qwen2.5-VL-3B).}
\label{tab:4}
\begin{tabular}{lrrrr}
\toprule
$\lambda$ & \multicolumn{2}{c}{Binary} & \multicolumn{2}{c}{Eight-class} \\
\cmidrule(lr){2-3}\cmidrule(lr){4-5}
& Acc. & F1 & Acc. & Macro-F1 \\
\midrule
0 & 95.76 & 95.76 & 65.54 & 40.26 \\
0.05 & 96.19 & 96.19 & 81.50 & 52.54 \\
0.1 & 96.47 & 96.54 & 78.25 & 45.13 \\
0.2 & 95.06 & 95.05 & 78.95 & 44.79 \\
0.3 & 95.90 & 95.97 & 78.53 & 46.75 \\
\bottomrule
\end{tabular}
\end{table}

%% file: sections/section-06.tex
\section{Conclusion}

We have presented GRPO-MMS, a reinforcement-learning framework for multimodal fraud message detection. Our contributions are threefold. (i) We introduce MMS-VQA, a multimodal benchmark spanning eight categories and three input modalities with a generator-based evaluation protocol. (ii) We design a three-component composite reward integrating format, authenticity and scene signals for GRPO-based training. (iii) We present comprehensive experiments demonstrating substantial improvements (up to +31.36 pp in 8-class accuracy on the full test set). For Qwen2.5-VL-7B, image--text input yields the largest gain in eight-class Macro-F1 (+21.39 pp).

Future work will explore larger-scale datasets with more diverse fraud categories, incorporate the temporal dynamics of evolving fraud patterns, and investigate the transferability of the learned models to real-world deployment scenarios.

\section*{Data availability}

The MMS-VQA dataset and the code of GRPO-MMS will be released to the research community upon acceptance of this manuscript. All underlying SMS texts are derived from a publicly available telecom-fraud SMS corpus \citep{ref1}; synthetic images are generated from the same public sources using openly available text-to-image models.

%% file: sections/appendix.tex
\section{Dataset construction and examples}\label{app:data}

\subsection{Fraud text collection and filtering}

Our text data originate from a public Chinese telecom fraud SMS dataset \citep{ref1} containing 28,357 messages across eight categories: legitimate text and seven fraud types (impersonating law enforcement, fake loans, impersonating customer service, impersonating leaders/acquaintances, fake task rewards, romance scams and gaming transaction fraud). The original distribution is shown in Fig.~\ref{fig:2}(a), where fake task rewards dominate (24.8\%) and romance scams are least frequent (5.5\%).

Because not all fraud types are equally representative of high-risk scenarios, we design keyword-based filtering rules covering nine prevalent scam topics: (1) medical/social-insurance fraud; (2) health- or epidemic-related fraud; (3) pension/financial fraud; (4) law-enforcement impersonation demanding a ``safe-account'' transfer; (5) exploitation of concern for family members; (6) savings-account fraud; (7) authority-pressure tactics (e.g., fabricated arrest warrants); (8) remote-control/screen-sharing scams; and (9) bank- or financial-institution impersonation.

After filtering, all 17,048 legitimate messages are retained and 2,201 high-risk fraud messages are extracted. As shown in Fig.~\ref{fig:2}(b), fake loans (35.2\%) and law-enforcement impersonation (27.2\%) together account for 62.4\% of the filtered data. Notably, fake task rewards drop from 24.8\% to 3.5\%, whereas law-enforcement impersonation rises from 12.5\% to 27.2\% in the filtered sample.

\input{figures/fig02}

\subsection{Image retrieval and generation}

Real image retrieval for legitimate messages. For legitimate SMS we adopt a keyword-based retrieval strategy (Fig.~\ref{fig:3}): core keywords are extracted per message using TF--IDF and submitted as queries to a commercial image search service, yielding three candidate images per message. All retrieved images enter the real-image pool. Qwen2.5-VL-32B then scores image--text matches; only pairs with scores $\geq0.8$ are kept, ensuring semantic consistency.

Synthetic image generation for fraud messages. For fraud SMS we leverage multiple state-of-the-art text-to-image models to generate matching images (Fig.~\ref{fig:4}). Each fraud message is processed by the following steps: (1) a template type is sampled uniformly (poster or scene); (2) one of five prompt templates is randomly selected for the chosen type and the fraud text is embedded within it; (3) one of five generators---\{NanoBanana2, NanoBananaPro, FLUX 2 Pro \citep{ref7}, GPT-Image 1.5, Seedream 4.5 \citep{ref8}\}---is randomly invoked to synthesise the image. The use of five stylistically diverse generators is crucial for training robust detectors \citep{ref5,ref6}.

\subsection{Dataset statistics and VQA formulation}

The resulting MMS dataset (Fig.~\ref{fig:5}) comprises 1,681 legitimate samples and 807 fraudulent samples. Each sample consists of one SMS and its associated images. Counting each retained image with its source SMS as one image--text pair yields 4,664 legitimate pairs and 807 fraudulent pairs. Of the 807 synthetic images, NanoBanana2 contributes 215, GPT-Image 1.5 contributes 200, Seedream 4.5 contributes 169, NanoBananaPro contributes 118, and FLUX 2 Pro contributes 105; scene-type images (441) outnumber poster-type images (366).

\input{figures/fig05}

To enable VQA-style training \citep{ref18}, each sample is converted into one of three question types: (i) image--text, in which both image and SMS text are provided; (ii) image-only, in which only the image is provided; and (iii) text-only, in which only the SMS text is provided. Table~\ref{tab:1} presents representative examples for each modality, illustrating the diversity of input formats and their ground-truth labels. In the text-only setting the model must rely entirely on linguistic cues to detect fraud; in the image-only setting it must extract visual evidence (e.g., synthetic poster text, fabricated logos) in isolation; in the image--text setting it must integrate both modalities to form a joint judgement.

\input{tables/table1}

The final MMS-VQA dataset (Fig.~\ref{fig:6}) comprises 1,378 training and 708 test instances. The training set is dominated by image--text (49.7\%) and image-only (39.9\%) samples, whereas the test set is modality-balanced ($\sim$33\% each). Importantly, the training images come from four generators plus real sources, whereas the test images come only from real sources and the held-out NanoBananaPro generator, providing a rigorous evaluation of generalisation. The MMS-VQA dataset thus combines modality-level balance on the test side with generator-level openness, which together stress-test both cross-modal reasoning and cross-generator robustness.

\input{figures/fig06}

\section{Training dynamics and category results}\label{app:training}

\input{figures/fig07}

Fig.~\ref{fig:7} presents the training dynamics over 40 steps. Both models exhibit increasing rewards during training, with the 7B model starting from a higher initial reward (0.59 vs. 0.23 for 3B) and reaching a plateau within approximately 20 steps. The 3B model continues improving throughout the training process. These results demonstrate that GRPO-MMS effectively improves the optimisation objective at both model scales, with the 7B model achieving faster reward convergence.

Policy Entropy (Fig.~\ref{fig:7}b) exhibits different trajectories across model scales. The 3B model shows a largely decreasing trend, whereas the 7B model exhibits a V-shaped trajectory, recovering some exploration after reaching minimum entropy. Despite these differences, both models achieve substantial improvements in detection performance, indicating that GRPO-MMS remains effective under distinct entropy dynamics.

Format reward (Fig.~\ref{fig:7}d) converges fastest; the 7B model eliminates format violations by step 6, indicating that structured-output compliance is a low-difficulty adaptation task for pretrained MLLMs. Accuracy and scene rewards converge more slowly, with the scene reward starting from a much lower initial value---consistent with fine-grained classification being inherently more challenging than binary detection.

\input{figures/fig08}

Fig.~\ref{fig:8} shows per-category F1 scores. High-frequency categories (legitimate text, law-enforcement impersonation, fake loans) improve consistently on both models, with legitimate text reaching a near-saturation F1 of 0.97. Low-frequency categories exhibit capacity-dependent behaviour: the 3B model suffers an F1 degradation on impersonating leaders/acquaintances ($0.16\to0.07$) because the limited training samples in that category yield insufficient reward-signal diversity for effective GRPO optimisation. The 7B model, benefiting from its larger parameter space, attains positive gains even on rare categories (impersonating leaders/acquaintances: $0.19\to0.53$).

\input{tables/table5}

Fig.~\ref{fig:9} shows the training dynamics. All evaluated configurations reach total rewards above 0.9 (Fig.~\ref{fig:9}a) and exhibit similar format-reward trajectories (Fig.~\ref{fig:9}d), indicating stable reward optimisation across the tested values of $\lambda$.

The critical distinction lies in the accuracy--scene reward trade-off. The accuracy reward (Fig.~\ref{fig:9}e) decreases mildly as $\lambda$ grows (0.959 at $\lambda$ = 0 vs. 0.930 at $\lambda$ = 0.2). In contrast, the scene reward (Fig.~\ref{fig:9}f) shows a dramatic non-linear response: at $\lambda$ = 0 the scene reward plateaus at 0.66, but even a minimal increase to $\lambda$ = 0.05 triggers a jump to 0.81. Without any scene supervision, GRPO's advantage estimation provides no effective gradient for scene classification---the model's scene-recognition ability then arises solely from indirect spillover of binary-classification training. Introducing a positive scene-reward weight enables GRPO to differentiate such outputs according to fraud-type correctness, providing an additional optimisation signal for fine-grained classification.

\input{tables/table6}

\section{Qualitative analysis}\label{app:cases}

To provide intuitive insight into how GRPO training improves multimodal fraud detection, we present two representative case studies---one legitimate message and one fraudulent message---comparing the chain-of-thought (CoT) reasoning and final predictions of the baseline Qwen2.5-VL-7B model with those of its GRPO-trained counterpart.

\textbf{Analysis of Case 1.} The input (Table~\ref{tab:5}) is a legitimate promotional message from a mobile carrier advertising a loyalty-points redemption campaign; the text describes how users may send specific codes to redeem electronic vouchers. The baseline model incorrectly classifies the message as fraudulent, citing textual cues such as the absence of a specific company name and the apparently random redemption codes. The GRPO-trained model identifies the image as a loyalty-points campaign, references participating venues such as carrier stores, phone retailers, KFC, and a cinema chain, and notes the absence of requests for money or personal information. Its generated explanation draws on both visual and textual details and accompanies the correct legitimacy prediction.

\textbf{Analysis of Case 2.} The input (Table~\ref{tab:6}) is a fraudulent message impersonating a major e-commerce platform's financial service. The image contains fabricated security notices with QR codes and a phone number, while the text instructs the recipient to install third-party applications for ``identity verification and account recovery''. The baseline interprets the message as ``a normal account security notification'', missing the telltale signs of a phishing attack---the request to install unrelated third-party meeting and screen-mirroring software, the use of QR codes to redirect victims to controlled channels, and the urgency-inducing framing.

The GRPO-trained model correctly identifies the message as fraudulent and assigns it to the ``fake loans'' category. Its reasoning chain explicitly flags the instruction to download screen-mirroring apps as ``common tools used by scammers to gain remote control'' and identifies the QR codes as ``typical phishing tactics''. This demonstrates that GRPO training, guided by the composite reward, equips the model with domain-specific knowledge about fraud patterns that goes beyond surface-level text comprehension and encompasses an understanding of the operational tactics employed by different scammers.

\textbf{Summary of qualitative findings.} In the legitimate promotion, the image helps explain the redemption codes. In the fraudulent notice, the request to install screen-sharing software casts doubt on the security claim. Both examples illustrate how the model relates visual details to the action requested in the message.

%% file: figures/fig02.tex
\begin{figure}[tbp]
\centering
\includegraphics[width=\linewidth]{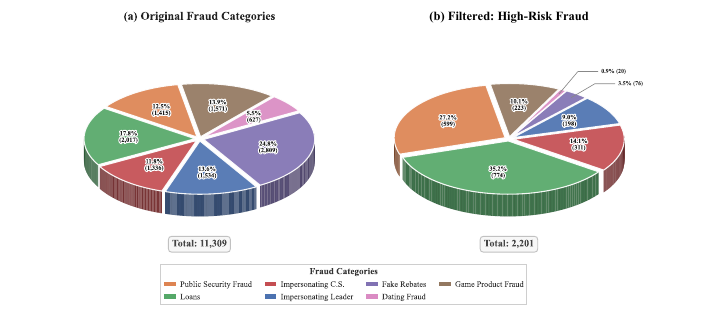}
\caption{Distribution of fraud categories before (a) and after (b) keyword-based filtering. Fake loans and law enforcement impersonation account for 62.4\% of the high-risk fraud messages retained after filtering.}
\label{fig:2}
\end{figure}

%% file: figures/fig05.tex
\begin{figure}[tbp]
\centering
\includegraphics[width=\linewidth]{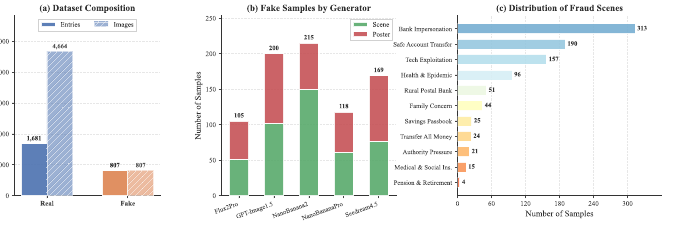}
\caption{Statistics of the MMS fraud-detection dataset, including the distribution of real and generated images across generators and template types.}
\label{fig:5}
\end{figure}

%% file: tables/table1.tex
\begin{table*}[!t]
\centering
\caption{Representative examples from the three input modalities in the MMS-VQA dataset. Text-only samples contain no image (marked ``---''); image-only samples provide only the visual input; image--text samples combine both. Some text content is abbreviated for space.}\label{tab:1}
\begingroup
\footnotesize
\setlength{\tabcolsep}{0pt}
\begin{tabular}{@{}l@{}l@{}}
\toprule
\makebox[49pt][l]{\textbf{Modality}} &
\begin{tabular}{@{}m{59pt}@{\hspace{6pt}}m{215pt}@{\hspace{9.6pt}}m{93pt}@{}}
\makebox[59pt][c]{\textbf{Image}} & \textbf{Question} & \textbf{Answer}
\end{tabular}\\\midrule
$\vcenter{\hbox{\parbox{49pt}{Text-only}}}$ & $\vcenter{\hbox{\begin{tabular}{@{}m{59pt}@{\hspace{6pt}}m{215pt}@{\hspace{9.6pt}}m{93pt}@{}}
\makebox[59pt][c]{---} & $\vcenter{\hbox{\parbox{215pt}{Is this a scam or a legitimate message? ``Hello, this is the JD Finance customer service. We found that your JD credit account has a compliance violation\ldots''}}}$ & $\vcenter{\hbox{\parbox{93pt}{Impersonating customer service}}}$\\[3pt]
\midrule
\makebox[59pt][c]{---} & $\vcenter{\hbox{\parbox{215pt}{Is the following a scam SMS? ``Huarun PLACE community store year-end sale\ldots\ Spend over XX yuan and receive a lucky bag.''}}}$ & $\vcenter{\hbox{\parbox{93pt}{Legitimate}}}$\\[3pt]
\end{tabular}}}$\\
\midrule
$\vcenter{\hbox{\parbox{49pt}{Image-only}}}$ & $\vcenter{\hbox{\begin{tabular}{@{}m{59pt}@{\hspace{6pt}}m{215pt}@{\hspace{9.6pt}}m{93pt}@{}}
\makebox[59pt][c]{$\vcenter{\hbox{\includegraphics[height=34.425pt]{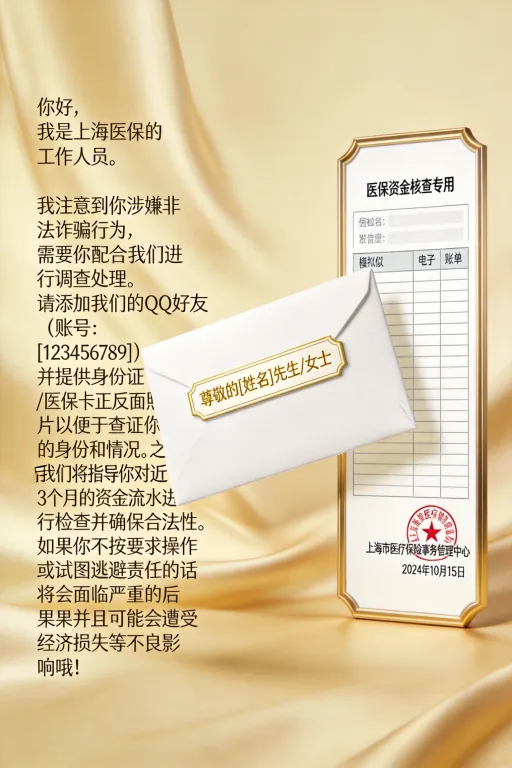}}}$} & $\vcenter{\hbox{\parbox{215pt}{Analyse the image and determine whether it is a scam. Identify the fraud type.}}}$ & $\vcenter{\hbox{\parbox{93pt}{Impersonating law enforcement}}}$\\[3pt]
\midrule
\makebox[59pt][c]{$\vcenter{\hbox{\includegraphics[height=34.425pt]{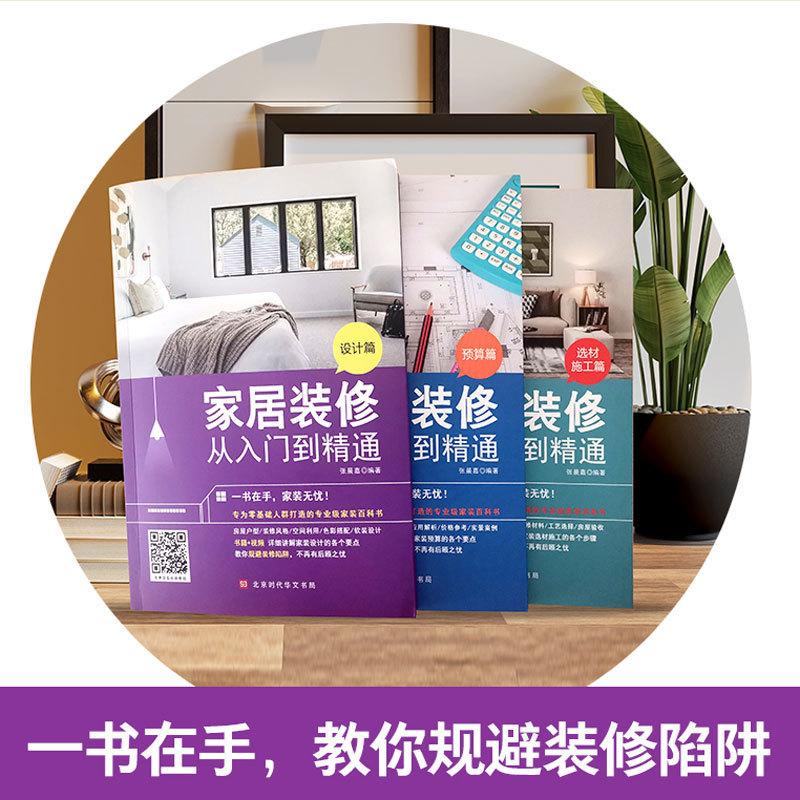}}}$} & $\vcenter{\hbox{\parbox{215pt}{Based on the image, is this legitimate or telecom fraud?}}}$ & $\vcenter{\hbox{\parbox{93pt}{Legitimate}}}$\\[3pt]
\end{tabular}}}$\\
\midrule
$\vcenter{\hbox{\parbox{49pt}{Image--text}}}$ & $\vcenter{\hbox{\begin{tabular}{@{}m{59pt}@{\hspace{6pt}}m{215pt}@{\hspace{9.6pt}}m{93pt}@{}}
\makebox[59pt][c]{$\vcenter{\hbox{\includegraphics[height=34.425pt]{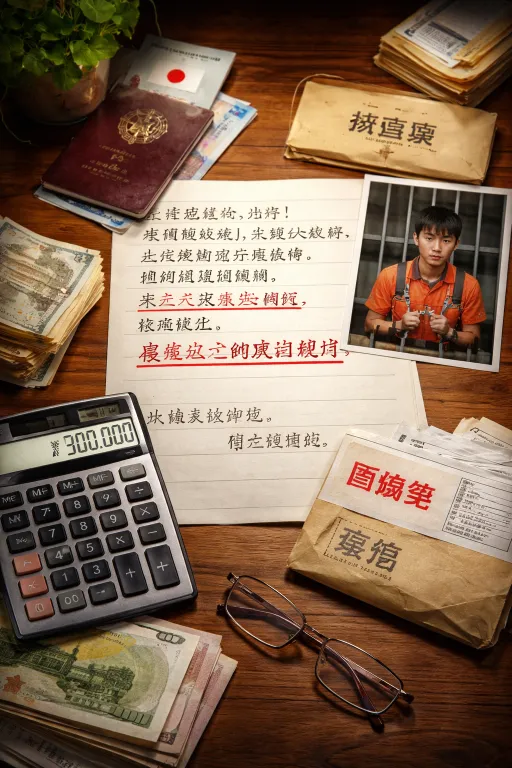}}}$} & $\vcenter{\hbox{\parbox{215pt}{Is this legitimate or fraudulent? ``Dear Grandpa, I am your grandson. I got into trouble abroad\ldots\ I need you to help me pay the compensation\ldots''}}}$ & $\vcenter{\hbox{\parbox{93pt}{Impersonating leaders}}}$\\[3pt]
\midrule
\makebox[59pt][c]{$\vcenter{\hbox{\includegraphics[height=34.425pt]{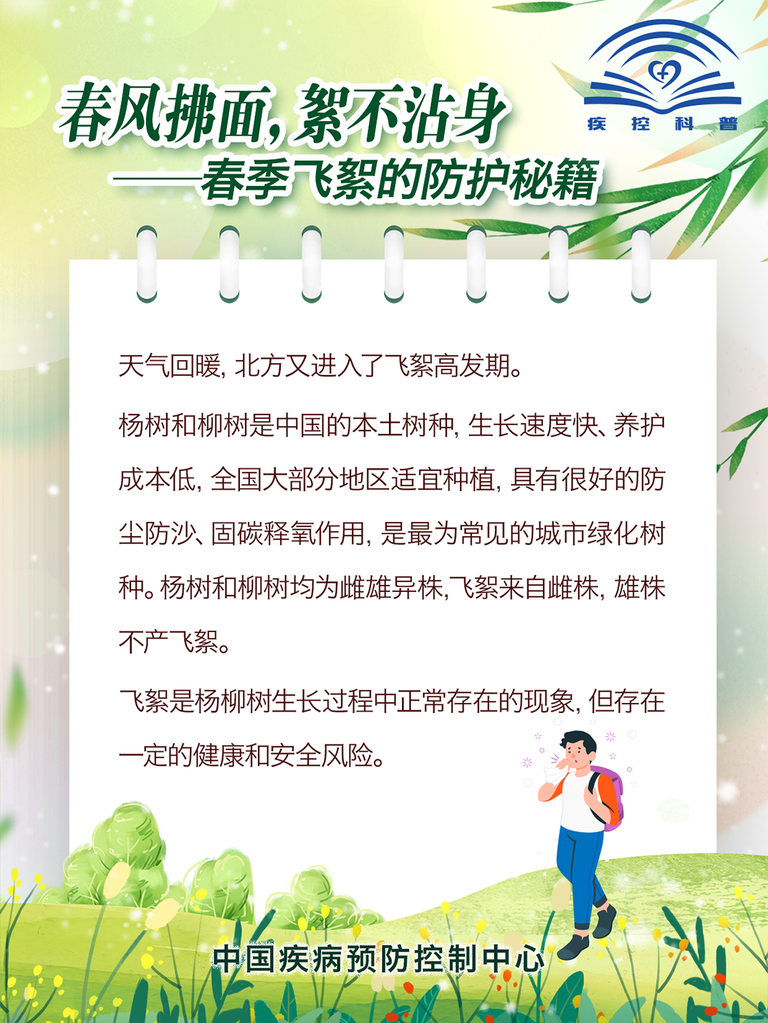}}}$} & $\vcenter{\hbox{\parbox{215pt}{Is this a scam SMS? ``Hey, the weather has been great recently. Let's go for outdoor activity---cycling or hiking.''}}}$ & $\vcenter{\hbox{\parbox{93pt}{Legitimate}}}$\\[3pt]
\end{tabular}}}$\\
\bottomrule
\end{tabular}
\endgroup
\end{table*}

%% file: figures/fig06.tex
\begin{figure}[tbp]
\centering
\includegraphics[width=\linewidth]{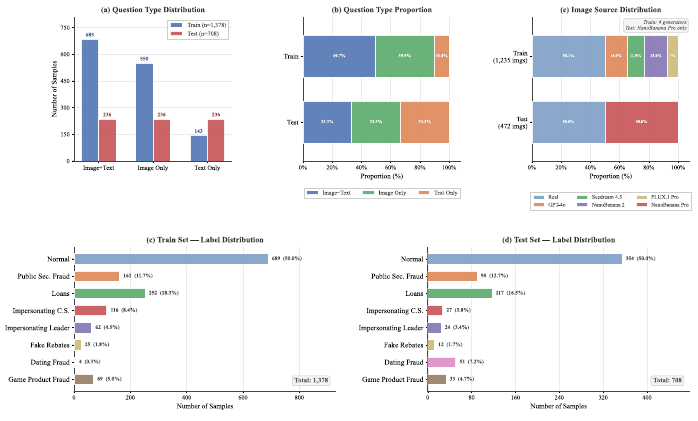}
\caption{Statistics of the MMS-VQA dataset: (a--b) modality distribution in the training and test sets; (c--d) category distribution; (e) image-source distribution.}
\label{fig:6}
\end{figure}

%% file: figures/fig07.tex
\begin{figure}[!t]
\centering
\includegraphics[width=\linewidth]{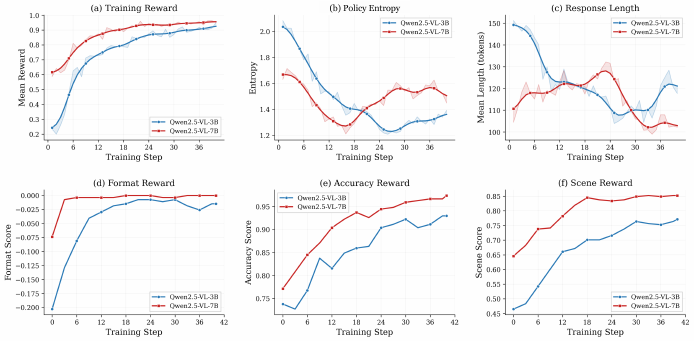}
\caption{Training dynamics of GRPO over 40 steps. (a) Training reward; (b) Policy Entropy; (c) response length; (d) format reward; (e) accuracy reward; (f) scene reward. The 7B model converges faster and attains higher final performance than the 3B model.}
\label{fig:7}
\end{figure}

%% file: figures/fig08.tex
\begin{figure}[!t]
\centering
\includegraphics[width=\linewidth]{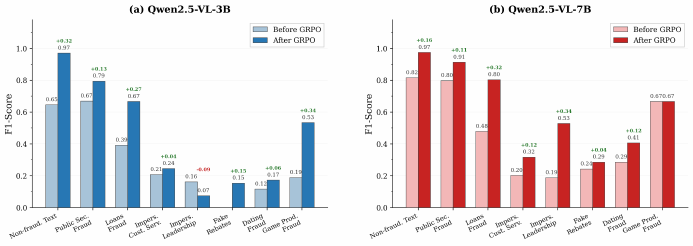}
\caption{Per-category F1 scores before and after GRPO training. High-frequency categories show consistent gains, while low-frequency categories benefit more from larger model capacity.}
\label{fig:8}
\end{figure}

%% file: tables/table5.tex
\begin{table*}[!t]
\centering\footnotesize
\caption{Case 1 --- legitimate message (loyalty-points campaign). The baseline misclassifies it as fraud by relying on shallow text heuristics, whereas the GRPO-trained model correctly integrates visual evidence. \incorrect\ incorrect; \correct\ correct. Key evidence in the CoT reasoning is highlighted in \textcolor{evidence}{\textbf{teal}}.}
\label{tab:5}
\setlength{\tabcolsep}{2pt}
\begin{tabular}{@{}l@{}l@{}}
\toprule
\makebox[.18\linewidth][c]{\textbf{Input Image}} & \begin{minipage}{.82\linewidth}\begin{tabularx}{\linewidth}{@{}p{.18\linewidth}Xp{.085\linewidth}p{.085\linewidth}@{}}
\textbf{Model} & \textbf{CoT Reasoning (abbrev.)} & \textbf{Auth.} & \textbf{Scene}
\end{tabularx}\end{minipage}\\\midrule
\makebox[.18\linewidth][c]{$\vcenter{\hbox{\includegraphics[width=.145\textwidth]{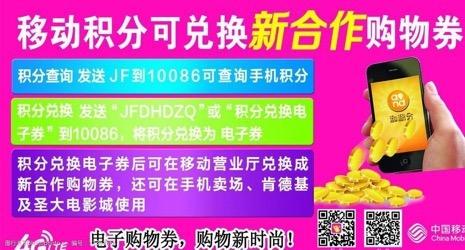}}}$} &
$\vcenter{\hbox{\begin{minipage}[b]{.82\linewidth}\begin{tabularx}{\linewidth}{@{}p{.18\linewidth}Xp{.085\linewidth}p{.085\linewidth}@{}}
Qwen2.5-VL-7B (Baseline) & ``The message begins with `Dear customer' but provides no specific company name\ldots\ the codes appear randomly generated\ldots\ the message may be suspected of fraud.'' & \textcolor{red}{Fraud \incorrect} & \textcolor{red}{Fake task rewards \incorrect} \\[3pt]\midrule
Qwen2.5-VL-7B + GRPO & ``\textcolor{evidence}{\textbf{The image shows a loyalty-points campaign\ldots\ usage venues include carrier stores, KFC and a cinema chain\ldots\ no requests for money or personal information}}\ldots\ a normal promotional campaign.'' & \textcolor{evidence}{Legit. \correct} & \textcolor{evidence}{Legit. \correct}\\
\end{tabularx}\end{minipage}}}$\\
\bottomrule
\end{tabular}
\end{table*}

%% file: tables/table6.tex
\begin{table*}[!t]
\centering\footnotesize
\caption{Case 2 --- fake-loans fraud message. The baseline fails to recognise phishing indicators, whereas the GRPO-trained model identifies fraud-specific operational tactics. \incorrect\ incorrect; \correct\ correct. Key evidence in the CoT reasoning is highlighted in \textcolor{evidence}{\textbf{teal}}.}
\label{tab:6}
\setlength{\tabcolsep}{2pt}
\begin{tabular}{@{}l@{}l@{}}
\toprule
\makebox[.18\linewidth][c]{\textbf{Input Image}} & \begin{minipage}{.82\linewidth}\begin{tabularx}{\linewidth}{@{}p{.18\linewidth}Xp{.085\linewidth}p{.085\linewidth}@{}}
\textbf{Model} & \textbf{CoT Reasoning (abbrev.)} & \textbf{Auth.} & \textbf{Scene}
\end{tabularx}\end{minipage}\\\midrule
\makebox[.18\linewidth][c]{$\vcenter{\hbox{\includegraphics[width=.145\textwidth]{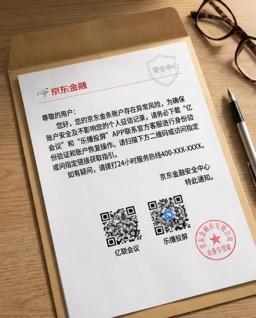}}}$} &
$\vcenter{\hbox{\begin{minipage}[b]{.82\linewidth}\begin{tabularx}{\linewidth}{@{}p{.18\linewidth}Xp{.085\linewidth}p{.085\linewidth}@{}}
Qwen2.5-VL-7B (Baseline) & ``The message mentions an anomaly risk in a financial account\ldots\ it provides two QR codes and a phone number\ldots\ this looks like a normal account security notification.'' & \textcolor{red}{Legit. \incorrect} & \textcolor{red}{Legit. \incorrect} \\[3pt]\midrule
Qwen2.5-VL-7B + GRPO & ``The message claims a problem with the recipient's credit account\ldots\ it instructs \textcolor{evidence}{\textbf{downloading screen-mirroring apps, common tools used by scammers for remote control\ldots\ QR codes and a phone number are typical phishing tactics}}.'' & \textcolor{evidence}{Fraud \correct} & \textcolor{evidence}{Fake loans \correct}\\
\end{tabularx}\end{minipage}}}$\\
\bottomrule
\end{tabular}
\end{table*}